%% file: manuscript_arxiv.tex
\documentclass[10pt,twocolumn,letterpaper]{article}
\input{preamble}
\usepackage{float}
\input{arxiv_tables}

\begin{document}
\renewcommand{\topfraction}{0.95}
\renewcommand{\dbltopfraction}{0.95}
\renewcommand{\textfraction}{0.05}
\renewcommand{\floatpagefraction}{0.85}
\setlength{\textfloatsep}{8pt plus 2pt minus 2pt}
\setlength{\floatsep}{6pt plus 2pt minus 2pt}
\setlength{\dbltextfloatsep}{8pt plus 2pt minus 2pt}
\setlength{\dblfloatsep}{6pt plus 2pt minus 2pt}
\captionsetup{aboveskip=3pt,belowskip=0pt}
\maketitle
\raggedbottom

\begin{abstract}
Block-causal autoregressive (AR) video diffusion is widely adopted for streaming generation and world modeling because it pairs parallel teacher-forcing flow matching (FM) during training with key--value (KV) caching at inference. However, FM supervises denoising only at noisy future destinations, propagating gradients to clean historical object tokens solely through cross-chunk attention and leaving the source states that write the KV cache without direct motion supervision. Analyzing cached representations shows that future displacement emerges in intermediate clean-history states upstream of KV routing. We therefore propose \textbf{Source Motion Forcing (SMF)}, which attaches a lightweight, training-only head to directly regress next-chunk 2D displacements from intermediate clean-history object tokens---overcoming indirect cross-chunk credit assignment with zero inference overhead. On pretrained Wan2.1, SMF accelerates convergence to match 70-epoch FM by epoch 50, raises five-epoch parabolic test accuracy from 37.99\% to 48.32\% (reducing latent prediction MSE by 24.8\%), and lowers rollout trajectory error in 3D billiards over FM and geometry attention distillation across multi-seed evaluations.
\end{abstract}

\section{Introduction}
\label{sec:intro}

Bidirectional video diffusion Transformers (DiTs)~\cite{dit,r1} denoise all frames jointly, preventing streaming rollouts and low-latency world modeling~\cite{dreamzero,fastwam,vpp}. Block-causal autoregressive (AR) generators~\cite{causvid,r17,r46} overcome this by pairing parallel chunk-wise teacher-forcing flow matching (FM) in training with layer-wise key--value (KV) caching of clean history at inference.
\begin{figure}[t]
\centering
\includegraphics[width=\columnwidth]{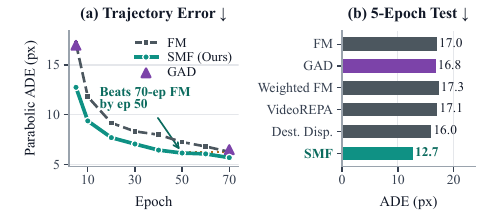}
\caption{\textbf{SMF accelerates trajectory learning on Wan2.1.} (a)~On parabolic validation ($N=256$), SMF ($\lambda=100$, L20) beats 70-epoch FM error by epoch 50. (b)~On 5-epoch test ($N=256$), SMF cuts ADE by $25.3\%$ relative to FM, beating Geometry Attention Distillation (GAD)~\cite{r7}, VideoREPA~\cite{r5}, and all baselines.}
\label{fig:teaser}
\end{figure}%
\begin{figure*}[t]
\centering
\includegraphics[width=\textwidth]{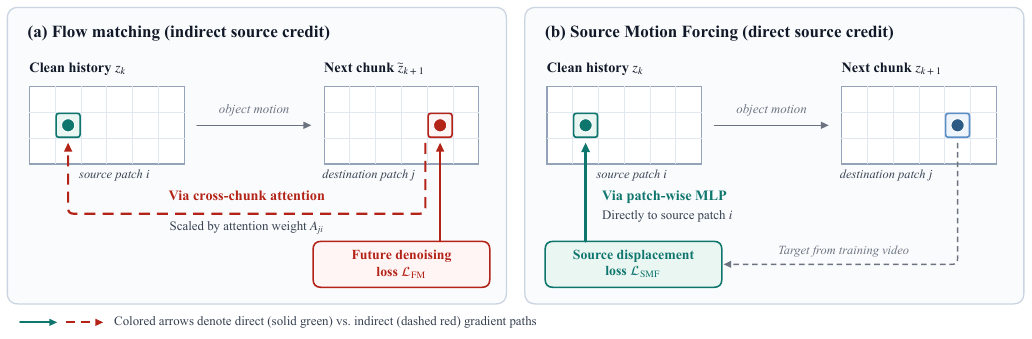}
\caption{\textbf{Two gradient paths to historical object tokens.} The dashed red path in (a) carries indirect gradients through cross-chunk attention, scaled by its attention weights. The solid green path in (b) applies displacement supervision directly to the clean source token.}
\label{fig:credit}
\end{figure*}%
Yet this standard recipe creates a spatial credit-assignment gap (Fig.~\ref{fig:credit}a): when an object moves from historical source patch $i$ to future destination patch $j$, FM supervises reconstruction only at the noisy destination $j$. Clean history tokens at $i$ have no output loss---serving solely to write the KV cache---and receive motion feedback only indirectly via cross-chunk attention, weakening whenever future queries fail to locate the moving object.

Existing remedies largely act on the future, context, or attention side: predicting future chunks or features~\cite{r5,r9,r10,r18,r19}, supervising noisy trajectory branches~\cite{r16,r23}, decoupling context computation or adding rollout/recomputation passes~\cite{r39,r40,r48,nar}, or distilling correspondences into cross-chunk attention as in Geometry Attention Distillation (GAD)~\cite{r7}. Yet these either alter single-pass teacher forcing or still route gradients through noisy future states and sensitive query--key alignments. We therefore ask: \emph{do clean history states that write the KV cache already encode future motion, and can supervising them directly at the source accelerate trajectory learning?}

Through KV interventions on Wan2.1~\cite{r1,r46} and controlled multi-object experiments, we find that cached keys and values steer motion---with intermediate value bands most influential---and that future displacement emerges in intermediate clean-history layers upstream of KV projection to guide RoPE key-phase addressing. Motivated by this, we propose \textbf{Source Motion Forcing (SMF)} (Fig.~\ref{fig:credit}b), a lightweight training-only head that regresses next-chunk 2D displacements directly from intermediate clean-history object tokens. Discarding the head at inference keeps native KV caching unchanged while markedly accelerating convergence---beating 70-epoch FM error by epoch 50 on Wan2.1 parabolic motion and cutting five-epoch test ADE by $25.3\%$ (Fig.~\ref{fig:teaser}). \textbf{Our contributions are:}
\begin{itemize}[leftmargin=*,nosep,topsep=2pt]
\item \textbf{Mechanistic analysis of cached motion.} Cached clean-history keys and values steer Wan2.1 trajectories (most strongly in intermediate value bands), while controlled grid experiments isolate mid-layer motion readout, RoPE phase addressing, and frozen-cache transfer (Figs.~\ref{fig:wan5211}--\ref{fig:grid}).
\item \textbf{Source Motion Forcing.} A zero-inference-overhead training objective that regresses next-chunk displacements directly from intermediate clean-history object tokens, bypassing indirect cross-chunk credit assignment.
\item \textbf{Faster convergence and stronger trajectories.} Across multi-seed evaluations, SMF accelerates learning and improves trajectory accuracy and L20 motion readout on grid, parabolic, and single- and multi-view 3D billiards tasks, including with off-the-shelf VGGT-$\Omega$~\cite{r45} correspondences.
\end{itemize}

\section{Related Work}
\label{sec:related}

\paragraph{Autoregressive video diffusion and future prediction.}
AR diffusion models generate frames or chunks sequentially~\cite{r3,r8,r17,r46}; CausVid~\cite{causvid} distills a bidirectional DiT into a block-causal KV-cached generator. Next Forcing~\cite{r18}, FCP~\cite{r10}, ProAR~\cite{r19}, and Video-Mirai~\cite{r9} add future-chunk or feature prediction objectives, whereas SCD~\cite{r39}, SGF~\cite{r48}, SGF+~\cite{r40}, and NAR~\cite{nar} decouple context computation, employ separate KV writers, or recompute caches to pass gradients across chunks. Recent works also curate or route historical KV caches to mitigate drift, speed up readout, or disentangle semantic anchoring from local motion~\cite{disenforcing,refforcing,scoutcache,sedimentkv}. SMF is complementary: it keeps one shared backbone and native KV caching unchanged at inference, directly shaping the clean source states that populate the cache via a training-only head.

\paragraph{Representation and motion supervision.}
Table~\ref{tab:aux-taxonomy} categorizes auxiliary objectives by readout location and target. Representation alignment methods supervise latent or visual features~\cite{r4,r5,r6,r24,r41}, Track4Gen~\cite{track4gen} aligns features along point tracks, GAD~\cite{r7} distills correspondences into cross-frame attention, and trajectory, flow, or scene-guided frameworks supervise future motion branches or condition generation on explicit spatiotemporal anchors~\cite{r16,r22,r23,r25,r26,r27,r37,r38,parforce,scenario}. SMF instead reads intermediate clean-history object tokens during training alone, using future positions solely as supervision targets without test-time conditioning inputs.

\paragraph{Clean-token auxiliary supervision.}
In vision-language-action (VLA) policies~\cite{r15,r21}, VLM backbones are natively trained to decode hidden states into next tokens or action representations; FoMoVLA~\cite{r15}, for example, predicts CoTracker3~\cite{r20} point tracks from clean image tokens alongside a foresight branch. Causal video DiTs differ fundamentally: flow matching supervises only noisy future tokens, whereas clean history tokens have no direct output loss and serve only as KV context. Yet we find that causal generators trained only with future prediction loss develop decodable displacement representations in intermediate clean-history layers upstream of KV routing. Turning this emergent mid-layer motion representation into a direct training target distinguishes SMF from prior methods, requiring neither extra inference decoders~\cite{r28,r29,r30,r42,r43} nor test-time RoPE optimization~\cite{r36}.

\paragraph{Analyzing physical representations.}
Prior work probes physical plausibility and quantities in video diffusion states~\cite{r31,r32}, interactions in video encoders~\cite{r33}, and attention flaws~\cite{r35}, while Motion by Queries~\cite{r34} transfers motion in bidirectional T2V models by injecting late-layer queries at inference. RigidBench separates trajectory and appearance errors~\cite{r13}, and recent forced-response analyses show that while flow-matching video models capture smooth oscillations, brief impacts and cross-frame state propagation remain fragile~\cite{forcedresponse}. Extending mechanistic analysis to block-causal generation, we isolate how cached clean-history keys and values store and route motion to future queries.

\begin{table*}[t]
\centering
\footnotesize
\caption{\textbf{Predictive and auxiliary supervision by readout location and target.} VLA policy regularizers~\cite{r15,r21} share a clean-token interface; SMF applies displacement supervision to history states that write the video generator's KV cache.}
\label{tab:aux-taxonomy}
\setlength{\tabcolsep}{8pt}
\renewcommand{\arraystretch}{1.05}
\begin{tabularx}{\textwidth}{@{}>{\raggedright\arraybackslash}p{0.23\textwidth}
  *{2}{>{\raggedright\arraybackslash}X}@{}}
\toprule
\textbf{Readout location}
  & \textbf{Target: Visual latents, features,\newline or attention distributions}
  & \textbf{Target: Explicit motion\newline (displacement, flow, or trajectories)} \\
\midrule
\textbf{Noisy target tokens,\newline future mask queries,\newline or cross-frame attention}
  & Next Forcing~\cite{r18}, FCP~\cite{r10}, ProAR~\cite{r19}, Video-Mirai~\cite{r9},\newline
    REPA~\cite{r4}, VideoREPA~\cite{r5}, CREPA~\cite{r41}, GAD~\cite{r7}
  & Track4Gen~\cite{track4gen}, VPM~\cite{r16},\newline
    Phys4D~\cite{r23}, WorldSync~\cite{r26}, MotionForesight~\cite{r30} \\
\midrule
\textbf{Clean history tokens\newline (observed source patches)}
  & Kim et al.~\cite{r21}
  & FoMoVLA (tracking branch)~\cite{r15};\newline \textbf{Source Motion Forcing (Ours)} \\
\bottomrule
\end{tabularx}
\end{table*}

\section{Preliminaries and Mechanism Analysis}
\label{sec:mechanism}

\subsection{Preliminaries: Chunk-Wise Teacher Forcing}
\label{sec:credit}

Given a video encoded by a causal 3D VAE into latent chunks $z_{0:K}=(z_0,\dots,z_K)$, an AR video diffusion model~\cite{causvid,r17} factorizes the joint distribution across chunks:
\begin{equation}
p_\theta(z_{0:K})=\prod_{k=0}^{K} p_\theta(z_k\mid z_{<k}).
\label{eq:ar-chain}
\end{equation}
For $k=0,\ldots,K-1$, each transition $p_\theta(z_{k+1}\mid z_{0:k})$ is modeled by rectified flow matching~\cite{r2,rectflow}. For noise $\epsilon\sim\mathcal N(0,I)$ and timestep $\tau\in[0,1]$, the corrupted target chunk and regression target velocity are
\begin{equation}
\widetilde z_{k+1}=(1-\tau)z_{k+1}+\tau\epsilon,
\qquad
v_{k+1}^\star=\epsilon-z_{k+1}.
\label{eq:fm-interp}
\end{equation}

To train all chunk transitions in parallel without sequential unrolling, chunk-wise teacher forcing (TF)~\cite{r17,r46} concatenates the clean context stream $z_{0:K-1}^{\mathrm{clean}}$ (at timestep $0$) and the noisy target stream $\widetilde z_{1:K}^{\mathrm{noisy}}$ (at timestep $\tau$) into a single packed forward pass under a block-causal attention mask $M_{\mathrm{TF}}$. Under $M_{\mathrm{TF}}$, each clean chunk $z_k$ attends only to the clean prefix $z_{0:k}$, producing the layer-wise keys and values (K/V) that form the KV cache during autoregressive inference, while each noisy target chunk $\widetilde z_{k+1}$ attends to tokens within $\widetilde z_{k+1}$ and to the cached clean prefix $z_{0:k}$. However, the flow-matching loss evaluates only the noisy target output stream $[\cdot]_{\mathrm{noisy}}$:
\begin{equation}
\begin{aligned}
&\mathcal L_{\mathrm{FM}}(\theta) = \mathbb E_{k,\tau,\epsilon}\!\Big[ w(\tau) \\
&\quad \cdot \big\|\big[v_\theta([z^{\mathrm{clean}},\widetilde z^{\mathrm{noisy}}],[0,\tau];M_{\mathrm{TF}})\big]_{\mathrm{noisy},k+1}
  - v_{k+1}^\star\big\|_2^2\Big],
\end{aligned}
\label{eq:fm}
\end{equation}
where $w(\tau)$ denotes the timestep weighting.

This packed formulation separates the destination where reconstruction is supervised from the historical source where motion evidence enters the cache. When an object moves from patch $i$ in clean chunk $z_k$ to patch $j$ in target chunk $z_{k+1}$, $\mathcal L_{\mathrm{FM}}$ directly supervises the noisy token at $j$, while the clean token at $i$ writes its state into the KV cache without direct supervision (Fig.~\ref{fig:credit}a). For pre-softmax attention logits $s_{ji}$, weights $A_{ji}=\operatorname{softmax}(s_{j:})_i$, and output $o_j=\sum_\ell A_{j\ell}V_\ell$, let $g_j=\partial\mathcal L_{\mathrm{FM}}/\partial o_j$. Writing $\nabla_{V_i}^{(j)}\mathcal L_{\mathrm{FM}}$ for the value-gradient contribution through query $j$,
\begin{equation}
\frac{\partial\mathcal L_{\mathrm{FM}}}{\partial s_{ji}}
= A_{ji}\langle g_j, V_i - o_j\rangle,
\qquad
\nabla_{V_i}^{(j)}\mathcal L_{\mathrm{FM}}
= A_{ji}\,g_j.
\label{eq:attn-grad}
\end{equation}
Direct gradient flow along attention edge $(j,i)$ scales with $A_{ji}$ and vanishes when future query $j$ fails to address historical source $i$ ($A_{ji}\to 0$). Although shared weights and multi-hop paths still pass indirect feedback, clean history tokens receive no direct source-side motion loss despite writing the KV cache from which future trajectories are retrieved. We examine what motion cues these history states encode and how they respond to direct supervision in two steps: testing whether cached keys and values steer trajectories in 30-layer Wan2.1 (Sec.~\ref{sec:wan5211}), and isolating how motion emerges across depth, guides RoPE addressing, and accelerates learning under source supervision in a four-layer grid Transformer (Secs.~\ref{sec:grid}--\ref{sec:cache}).

\subsection{Cached Historical Keys and Values Control Motion in Wan2.1}
\label{sec:wan5211}

\begin{figure}[t]
\centering
\includegraphics[width=\columnwidth]{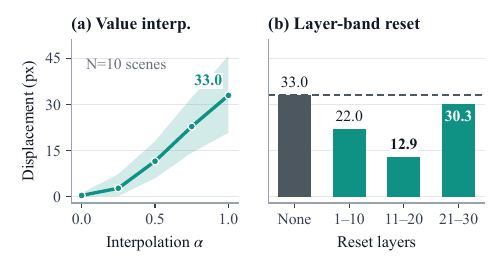}
\caption{\textbf{Historical value vectors steer generated motion in Wan2.1.} Mean fourth-frame displacement of the struck ball across 10 collision scenes, with incoming-ball keys fixed to $K_m$. (a)~Interpolating the incoming ball's cached value vectors $V_\alpha=V_s+\alpha(V_m-V_s)$ from static ($s$) to moving ($m$) history smoothly increases displacement (shaded: $95\%$ CI). (b)~Resetting one layer band of incoming-ball values to $V_s$ reduces displacement most in intermediate blocks L11--20.}
\label{fig:wan5211}
\end{figure}

To test whether cached clean-history representations steer generated trajectories, we intervene on cached object keys and values in a Causal-rCM~\cite{r46} Wan2.1-1.3B checkpoint~\cite{r1} fine-tuned on the billiards dataset (Sec.~\ref{sec:billiards}) under fixed sampling noise. Across $N=10$ held-out collision scenes where the struck ball remains consistently trackable across every intervention condition (with matching trends across the broader candidate pool), an incoming ball strikes a target ball after three clean history chunks ($z_0$--$z_2$); we pair each moving history ($m$) with a static control ($s$) formed by repeating the final pre-contact frame over $z_0$--$z_2$. Keeping the struck ball's moving history intact and fixing the incoming ball's keys to $K_m$, linearly interpolating the incoming ball's cached values $V_\alpha=V_s+\alpha(V_m-V_s)$ causes the struck ball's mean displacement to increase monotonically (Fig.~\ref{fig:wan5211}a). Conversely, fixing $V_m$ and replacing $K_m$ with $K_s$ sharply reduces displacement, supporting a dual role in which historical keys steer query addressing while cached values transmit motion magnitude and direction.

\begin{figure*}[t]
\centering
\includegraphics[width=\textwidth]{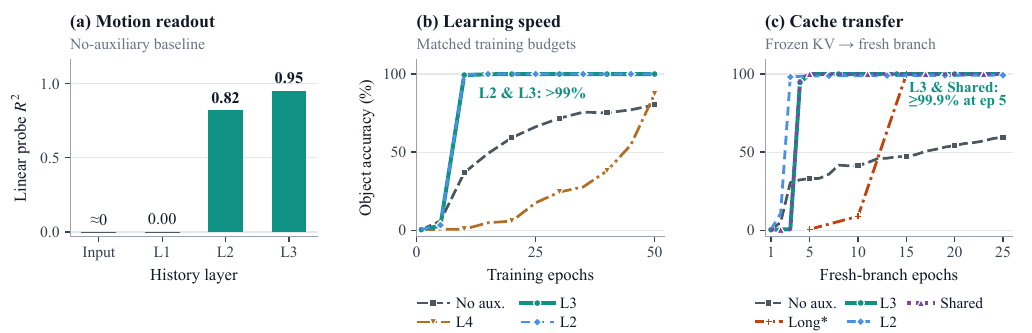}
\caption{\textbf{Motion representations and intermediate supervision on the synthetic grid.} (a)~Linear velocity probes on the no-auxiliary baseline. (b)~Training with auxiliary supervision at different history layers. (c)~Fresh future branches read frozen history K/V (epochs 1--25); ``Shared'' uses one auxiliary head across L1--L4, and Long* trains no-auxiliary history longer (16,500 updates, larger position pool).}
\label{fig:grid}
\end{figure*}

Resetting incoming-ball values to $V_s$ one depth band at a time attenuates mean displacement most strongly in intermediate blocks L11--20 (Fig.~\ref{fig:wan5211}b), compared with early (L1--10) or late (L21--30) blocks. Targeted subspace and head ablations further reveal that zeroing out a learned low-dimensional velocity-probe subspace---or ablating an individual mid-layer attention head---leaves nearly all generated motion intact, whereas removing its high-dimensional complement collapses displacement. Motion cues in pretrained video DiTs are therefore distributed across intermediate features rather than confined to a single linear direction or attention head, motivating direct supervision on full hidden states upstream of $W_K$ and $W_V$.

\subsection{Motion Is More Readily Decoded from Intermediate History States}
\label{sec:grid}

To isolate how history states form and route motion without 3D VAE compression or appearance confounders, we construct a $16\times16$ grid task with 16 objects moving at independent constant velocities. Each object carries a fixed orthogonal identity vector across three frames. A four-layer causal Transformer observes two history frames ($t_0,t_1$) and predicts identity vectors over the masked third frame ($t_2$). We decode each object's predicted location by maximizing the inner product with its identity vector across grid cells, evaluating against the ground-truth future location $p_1+(p_1-p_0)$. In the baseline trained only with masked future identity-embedding MSE (Fig.~\ref{fig:grid}a), velocity probes on $t_1$ history object tokens explain little variation in early layers but rise sharply at L2 and L3, upstream of subsequent KV projections. By contrast, matched probes on future destination tokens $(t_2,p_2)$ across network depth remain much weaker in intermediate layers (e.g., L3 linear $R^2$ of $0.45$ vs.\ $0.95$ on history sources) and reach strong readout only at the final layer L4---confirming that the transformer first computes velocity on observed history tokens before routing it to future queries.

\paragraph{How history attention turns position change into a motion representation.}
Consider an object at $p_0$ in frame $t_0$ and $p_1$ in frame $t_1$, placing its past token at relative offset $\delta_{ij}=p_0-p_1=-v$. When $(t_1,p_1)$ attends back to $t_0$, object identity distinguishes its own past from other objects while 2D RoPE makes the attention score vary with $\delta_{ij}$. Because attention weights control how $t_0$ value vectors mix into $(t_1,p_1)$, any systematic score difference that varies with $\delta_{ij}$---even without giving the past token the highest score---can encode displacement into the $(t_1,p_1)$ state.

Empirically, the baseline's L2 attention logits follow an additive decomposition under 2D RoPE frequencies $\{\omega_m\}$: $s_h(i,j)\approx F_h(\delta_{ij})-G_h(\delta_{ij})\,\mathbf{1}[\mathrm{ID}_i=\mathrm{ID}_j]$, combining a background offset curve $F_h(\delta_{ij})$ for different-object pairs with a low-frequency same-identity contrast $-G_h(\delta_{ij})<0$ carried primarily by low-frequency RoPE channels. Although same-identity pairs receive suppressed rather than maximal scores, the resulting logit on an object's own past token varies smoothly with displacement ($F_h(-v)-G_h(-v)$, explaining $\approx99\%$ of held-out logit variance), routing velocity into the $(t_1,p_1)$ value mixture.

\subsection{Historical Motion Steers Future Addressing via RoPE Phases}
\label{sec:patching}

\begin{table}[t]
\centering
\small
\caption{\textbf{Counterfactual patching at token $(t_1,p_1)$ on the synthetic grid.} Entries count scenes, out of 256, in which the attention peak or predicted object location moves to the donor future cell.}
\label{tab:patch}
\TablePatching
\end{table}

How does future generation use the motion information at $(t_1,p_1)$? We pair each held-out scene with a counterfactual donor scene in which the selected object occupies the same cell $(t_1,p_1)$ with identical identity and neighbors, but arrived from a different cell in $t_0$. In Table~\ref{tab:patch}, transplanting either the donor's L3 hidden state or the pre-RoPE key of L4 head~1 (L4H1) at $(t_1,p_1)$ redirects nearly all L4H1 attention peaks and most predicted locations to the donor's future cell. Phase-only replacement of the pre-RoPE L4H1 key redirects attention peaks in $238/256$ scenes and predicted object locations in $163/256$, whereas magnitude-only replacement ($0/256$) or perturbing the frozen L3 state solely along a linear velocity probe's direction (minimum-norm edit, $0/256$) shifts neither.

Writing the $m$-th two-channel pre-RoPE query at candidate future cell $x$ as $a_m e^{\mathrm{i}\alpha_m}$ and the history key at $p=p_1$ as $b_m e^{\mathrm{i}\beta_m}$, their 2D RoPE~\cite{r14} inner product sums to
\begin{equation}
\sum_m a_m b_m\cos\!\left[\omega_m^\top(x-p)+\alpha_m-\beta_m\right].
\label{eq:rope}
\end{equation}
For fixed $p$ and spatially uniform $(a_m,\alpha_m)$, shifting $\beta_m$ translates where each frequency's cosine term peaks across $x$, whereas scaling $b_m$ only reweights frequency bands. Together with the failure of minimum-norm linear-probe edits on the frozen model, Eq.~\eqref{eq:rope} indicates that redirecting future localization depends on coordinated key-phase geometry shaped by upstream computation rather than on a single linearly decoded direction---motivating direct supervision on intermediate history states during training.

\subsection{Intermediate History Supervision Accelerates Learning}
\label{sec:cache}

Given that motion information flows through history states into downstream K/V caches, where should training supervise it? Because future queries read history K/V at every layer, an intermediate history state has already integrated multi-frame cues from earlier layers while still feeding all subsequent K/V projections, making it a natural location for direct supervision. Consistent with this intuition, supervising velocity on $t_1$ object tokens at L2 or L3 rapidly accelerates localization learning under matched budgets, substantially outperforming both the unguided baseline and final-layer L4 supervision (Fig.~\ref{fig:grid}b). Freezing the history K/V cache and training fresh future predictors from a common initialization (Fig.~\ref{fig:grid}c) further shows that a fresh branch conditioned on L3-supervised history converges within a few epochs (already exceeding $99.9\%$ accuracy by epoch~5, vs.\ $33.0\%$ from matched unguided history), demonstrating a directly transferable cache advantage.

\begin{figure*}[t]
\centering
\includegraphics[width=\textwidth]{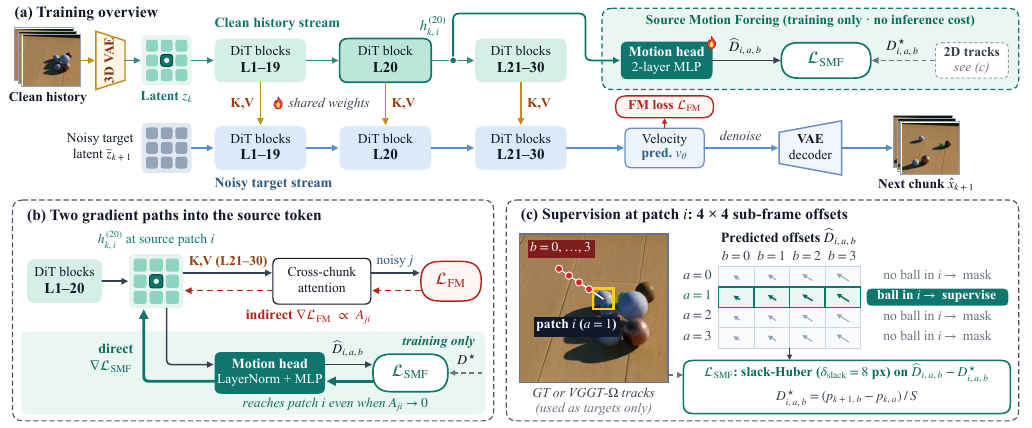}
\caption{\textbf{Source Motion Forcing.} (a)~Clean-history and noisy-target streams share DiT weights, reading history K/V at every block while tapping post-block $h_{k,i}^{(20)}$ during training. (b)~FM gradients reach $h_{k,i}^{(20)}$ indirectly via cross-chunk attention ($\propto A_{ji}$, dashed red), whereas $\mathcal L_{\mathrm{SMF}}$ supervises it directly (solid green). (c)~Each patch predicts $4\times4$ offsets $\widehat D_{i,a,b}$, supervising row $a$ when patch $i$ is occupied.}
\label{fig:method}
\end{figure*}

\paragraph{Supervision location vs.\ objective form.}
Does this speedup come from the regression head itself, or from supervising intermediate historical source tokens? Comparing readout locations and auxiliary objectives across multi-seed weight sweeps at L3 and L4 isolates the key factor. Attaching the displacement head to \textbf{history source} tokens $(t_1,p_1)$ at L3 consistently exceeds $99\%$ accuracy by epoch~10 across a $16\times$ weight range with negligible seed variance, whereas attaching the \emph{same} head to \textbf{future destination} tokens $(t_2,p_2)$ fails to reproduce this early acceleration at either L3 or L4: larger weights actively impede training, while smaller weights merely approach the unguided baseline. Even at L4---where destination tokens already support strong probe readout---destination supervision remains below the baseline across all tested weights.
A similar contrast holds under GAD-style cross-frame attention supervision~\cite{r7}, which trains future queries at $(t_2,p_2)$ to attend to their historical source keys at $(t_1,p_1)$. Isolating the two gradient paths by passing this attention loss through either future queries (\textbf{Q-only}) or historical keys (\textbf{K-only}) shows that \textbf{Q-only} collapses at moderate-to-large weights and trails the baseline in three-seed learning-curve area across every tested weight, whereas \textbf{K-only} and \textbf{Q+K} help only at carefully tuned weights with pronounced seed-to-seed instability. Directly supervising intermediate clean-history states is therefore far more reliable than routing supervision through noisy future states or fragile query--key alignments.

\section{Source Motion Forcing}
\label{sec:method}

\input{method_experiments}
{\small\input{references}}
\clearpage
\input{qualitative_showcase}
\end{document}

%% file: preamble.tex
\usepackage[pagenumbers]{preprint}
\usepackage{array}
\usepackage{tabularx}
\usepackage{placeins}
\usepackage{microtype}
\definecolor{linkblue}{rgb}{0.21,0.49,0.74}
\usepackage[pagebackref,breaklinks,colorlinks,allcolors=linkblue]{hyperref}
\makeatletter
\AtBeginDocument{%
  \let\SMF@citexnum\NAT@citexnum
  \def\NAT@citexnum[#1][#2]#3{%
    \Hy@backout{#3}%
    \SMF@citexnum[#1][#2]{#3}%
  }%
  \let\@citex\NAT@citexnum
}
\makeatother
\graphicspath{{figures/}{../figures/}}
\title{Source Motion Forcing for Trajectory-Consistent Causal Video Generation}
\author{%
{\normalsize Kai Wu$^{1}$\quad Lesi Wei$^{1}$\quad Xinji Tan$^{1}$\quad Shuning Jia$^{1}$\quad Jiabo Zhan$^{1}$\quad Hao Yu$^{1}$\quad Chun Yuan$^{1\dagger}$}\\[3pt]
{\normalsize $^{1}$Tsinghua University}\\[2pt]
{\small $^{\dagger}$Corresponding author.}
}

%% file: arxiv_tables.tex
\newcommand{\TablePatching}{%
\setlength{\tabcolsep}{4pt}%
\begin{tabular}{@{}lrr@{}}
\toprule
Intervention & \shortstack{Peak\\shift} & \shortstack{Prediction\\shift} \\
\midrule
L3 history hidden state & 251/256 & 224/256 \\
L4H1 full history key & 251/256 & 222/256 \\
L4H1 phase-only patching & \textbf{238/256} & \textbf{163/256} \\
L4H1 magnitude-only patching & 0/256 & 0/256 \\
Linear probe: minimum-norm edit & 0/256 & 0/256 \\
\bottomrule
\end{tabular}%
}

\newcommand{\TableParabolicTest}{%
\setlength{\tabcolsep}{2.4pt}%
\begin{tabular}{@{}lrrr@{}}
\toprule
Method & \shortstack{Success\\(\%) $\uparrow$} & \shortstack{ADE\\(px) $\downarrow$} & \shortstack{Latent\\MSE $\downarrow$} \\
\midrule
\multicolumn{4}{@{}l}{\textit{Five-epoch baseline comparison (640 updates)}} \\
FM & 37.99 & 16.99 & 0.08807 \\
GAD~\cite{r7} & 38.07 & 16.75 & 0.08656 \\
Target-Weighted FM & 37.40 & 17.30 & 0.09505 \\
VideoREPA~\cite{r5} & 38.34 & 17.07 & 0.08821 \\
Destination Disp. & 39.39 & 15.99 & 0.08444 \\
\textbf{SMF (Ours)} & \textbf{48.32} & \textbf{12.69} & \textbf{0.06622} \\
\midrule
\multicolumn{4}{@{}l}{\textit{Five-epoch 3-seed replication (mean $\pm$ SD)}} \\
FM & $37.47\pm1.18$ & $17.26\pm0.54$ & $0.0894\pm0.0024$ \\
\textbf{SMF (Ours)} & $\mathbf{48.27}\pm1.44$ & $\mathbf{12.47}\pm0.43$ & $\mathbf{0.0651}\pm0.0019$ \\
\midrule
\multicolumn{4}{@{}l}{\textit{Long-horizon (70 epochs, 8,960 updates)}} \\
FM & 77.77 & 5.75 & 0.02643 \\
GAD~\cite{r7} & 76.01 & 6.02 & 0.02781 \\
Target-Weighted FM & 76.87 & 5.78 & 0.02696 \\
VideoREPA~\cite{r5} & 76.48 & 5.98 & 0.02814 \\
\textbf{SMF (Ours)} & \textbf{80.11} & \textbf{5.47} & \textbf{0.02430} \\
\bottomrule
\end{tabular}%
}

\newcommand{\TableScaling}{%
\setlength{\tabcolsep}{2.5pt}%
\begin{tabular*}{\columnwidth}{@{\extracolsep{\fill}}lrrrr@{}}
\toprule
Method & \shortstack{FDE\\(px) $\downarrow$} & \shortstack{ADE\\(px) $\downarrow$} & \shortstack{Unmatch\\(\%) $\downarrow$} & \shortstack{Latent\\MSE $\downarrow$} \\
\midrule
\multicolumn{5}{@{}l}{\textbf{Standard training (single-view, 2,000 updates)}} \\
FM & 31.92 & 21.01 & 19.63 & 0.05021 \\
GAD~\cite{r7} & 33.27 & 21.46 & 19.90 & 0.05096 \\
Target-Weighted FM & 31.78 & 21.09 & 19.95 & 0.05074 \\
VideoREPA (TRD)~\cite{r5} & 31.94 & 21.20 & 19.83 & 0.05028 \\
\textbf{SMF (GT, Ours)} & \textbf{29.99} & \textbf{20.33} & \textbf{18.85} & \textbf{0.04922} \\
\midrule[0.8pt]
\addlinespace[2pt]
\multicolumn{5}{@{}l}{\textbf{Extended training (four-view, 6,000 updates)}} \\
FM & 29.35 & 19.09 & 17.67 & 0.04656 \\
\textbf{SMF (VGGT-$\Omega$, Ours)} & \textbf{27.41} & 18.28 & 17.31 & 0.04566 \\
\textbf{SMF (GT, Ours)} & 27.72 & \textbf{18.13} & \textbf{16.62} & \textbf{0.04533} \\
\bottomrule
\end{tabular*}%
}

\newcommand{\TableBilliardsSeeds}{%
\setlength{\tabcolsep}{2.2pt}%
\resizebox{\columnwidth}{!}{%
\begin{tabular}{@{}lrrrr@{}}
\toprule
 & \multicolumn{2}{c}{\textbf{High-motion ($1{,}024$)}} & \multicolumn{2}{c}{\textbf{Random ($1{,}000$)}} \\
\cmidrule(lr){2-3}\cmidrule(l){4-5}
Method & ADE (px) & LPIPS ($10^{-3}$) & ADE (px) & LPIPS ($10^{-3}$) \\
\midrule
FM & $18.78\pm0.11$ & $103.9\pm0.4$ & $13.19\pm0.09$ & $70.9\pm0.1$ \\
\textbf{SMF (VGGT)} & $18.20\pm0.11$ & $102.5\pm0.2$ & $12.94\pm0.15$ & $70.2\pm0.2$ \\
\textbf{SMF (GT)} & $\mathbf{18.04}\pm0.06$ & $\mathbf{102.3}\pm0.2$ & $\mathbf{12.77}\pm0.12$ & $\mathbf{70.0}\pm0.3$ \\
\bottomrule
\end{tabular}}%
}

\newcommand{\TableDesignSummary}{%
\setlength{\tabcolsep}{4pt}%
\begin{tabular}{@{}lrr@{}}
\toprule
Configuration & Success (\%) $\uparrow$ & ADE (px) $\downarrow$ \\
\midrule
L10 MLP & 45.40 & 13.40 \\
L17 MLP & 46.29 & 13.53 \\
L18 MLP & 45.48 & 13.48 \\
\textbf{L20 MLP (default)} & \textbf{48.32} & 12.69 \\
L21 MLP & 48.28 & \textbf{12.52} \\
L22 MLP & 47.15 & 12.74 \\
L23 MLP & 46.57 & 13.32 \\
L30 MLP & 46.22 & 13.31 \\
L20 Linear & \textbf{48.32} & 12.58 \\
\bottomrule
\end{tabular}%
}

\newcommand{\TableModelReadout}{%
\setlength{\tabcolsep}{4.5pt}%
\begin{tabular}{@{}lrr@{}}
\toprule
Model & Ridge ADE (px) $\downarrow$ & MLP ADE (px) $\downarrow$ \\
\midrule
\multicolumn{3}{@{}l}{\textit{All-baseline comparison}} \\
FM & 13.23 & 11.42 \\
GAD~\cite{r7} & 12.69 & 11.07 \\
Target-Weighted FM ($10\times$) & 12.99 & 11.02 \\
VideoREPA (TRD)~\cite{r5} & 13.20 & 11.74 \\
\textbf{SMF (Ours)} & \textbf{9.27} & \textbf{8.26} \\
\midrule
\multicolumn{3}{@{}l}{\textit{Three-seed replication (mean $\pm$ SD)}} \\
FM & $13.42\pm0.24$ & $11.52\pm0.26$ \\
\textbf{SMF (Ours)} & $\mathbf{8.91}\pm0.32$ & $\mathbf{8.10}\pm0.15$ \\
\bottomrule
\end{tabular}%
}

\newcommand{\TableTargetPrecision}{%
\setlength{\tabcolsep}{4pt}%
\begin{tabular}{@{}lrrrr@{}}
\toprule
Target & Slack (px) & Success (\%) $\uparrow$ & ADE (px) $\downarrow$ & Latent MSE $\downarrow$ \\
\midrule
Exact & 8 & 48.32 & 12.69 & 0.06622 \\
Exact & 0 & 48.17 & \textbf{12.50} & \textbf{0.06510} \\
Patch & 8 & 47.23 & 13.11 & 0.06740 \\
Patch & 0 & \textbf{48.56} & 12.58 & 0.06582 \\
\bottomrule
\end{tabular}%
}

%% file: method_experiments.tex
\label{sec:regression}

At a high level, Source Motion Forcing attaches a lightweight, training-only MLP head to an intermediate clean-history layer and trains each observed object token to directly regress its 2D displacements into the next chunk---discarding the head at inference to keep native KV caching unchanged (Fig.~\ref{fig:method}a). Concretely, on pretrained Wan2.1-T2V-1.3B~\cite{r1}, the causal 3D VAE groups every four frames after the initial frame into one latent chunk. Between clean history chunk $z_k$ and target chunk $z_{k+1}$, each spatial patch $i$ spans four source sub-frames $a\in\{0,\ldots,3\}$ paired with four target sub-frames $b\in\{0,\ldots,3\}$, forming $4\times4=16$ sub-frame pairs. At each patch $i$, the head predicts 16 two-dimensional offsets $\widehat D_{i,a,b}$ (Fig.~\ref{fig:method}c). Whenever an object occupies patch $i$ at source sub-frame $a$, its normalized displacements $D^\star_{i,a,b}=(p_{k+1,b}-p_{k,a})/S$ (image width $S$) supervise the four outputs $(\widehat D_{i,a,b})_{b=0}^3$ for row $a$. We exclude invalid source--target pairs and mask supervision when multiple objects assign conflicting targets to the same source patch and sub-frame. Readout uses observed history only, with future coordinates serving solely as targets.

\paragraph{Intermediate supervision at L20.}
Using one-based block indexing, we attach the SMF head to the post-block state $h_k^{(20)}$ at block \textbf{L20} of Wan2.1's 30 layers (Fig.~\ref{fig:method}b), applying affine-free LayerNorm and a two-layer SiLU MLP. Motivated by Fig.~\ref{fig:wan5211}b, supervising $h_k^{(20)}$ shapes L1--20 via backpropagation while influencing downstream key and value representations in L21--30. We fix L20, the MLP head, $\delta_{\mathrm{slack}}=8$~px, and $\lambda=100$ across all main Wan evaluations, ablating each choice in Sec.~\ref{sec:analysis}.

\paragraph{Displacement loss.}
For each chunk transition, let $v=(i,a,b)\in\mathcal V$ index valid, visible foreground supervision tuples. To tolerate patch-center discretization and correspondence noise, we apply a radial slack of $\delta_{\mathrm{slack}}=8$~px, equal to half the spatial patch stride, followed by a Huber penalty $H_\delta$ with $\delta=8$~px:
\begin{align}
r_v &= \max\!\left(S\|\widehat D_v-D_v^\star\|_2 - \delta_{\mathrm{slack}},\, 0\right), \nonumber\\
\mathcal L &= \mathcal L_{\mathrm{FM}} + \lambda\mathcal L_{\mathrm{SMF}}, \;\;
\mathcal L_{\mathrm{SMF}} = \frac{1}{|\mathcal V| S^2}\!\sum_{v\in\mathcal V} H_\delta(r_v),
\label{eq:motion}
\end{align}
where $\widehat D_v$ is the predicted normalized displacement and $\delta_{\mathrm{slack}}$ thresholds residuals rather than ground-truth motion magnitude.

\section{Experiments}
\label{sec:experiments}

On pretrained Wan2.1-1.3B, we compare SMF ($\lambda=100$ at L20) against FM and three general baselines across both tasks: \textbf{GAD}~\cite{r7} (distilling destination-to-source attention from the same trajectory labels), \textbf{Target-Weighted FM} ($10\!:\!1$ upweighting on future object patches), and an adapted \textbf{VideoREPA} Token Relation Distillation (TRD)~\cite{r5} baseline (aligning cross-chunk token similarities to a frozen VideoMAEv2 teacher). We additionally evaluate \textbf{Destination Disp.} (attaching the same L20 head at $\lambda=100$ to noisy destination patches) on parabolic motion to isolate supervision placement, and off-the-shelf \textbf{VGGT-$\Omega$}~\cite{r45} correspondences on billiards.

\begin{figure*}[t]
\centering
\includegraphics[width=\textwidth]{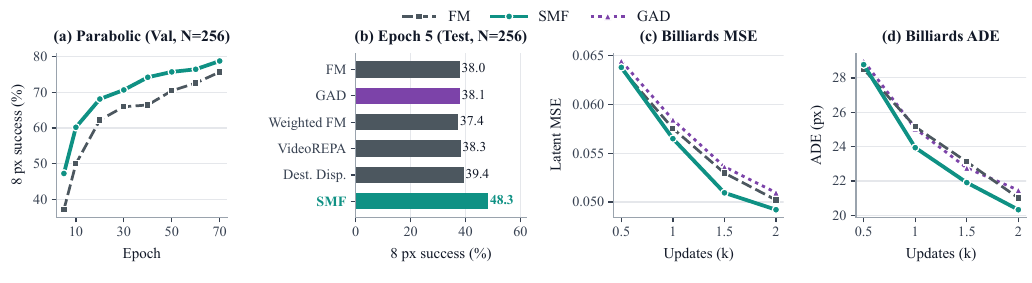}
\caption{\textbf{Learning curves and baseline comparisons.} (a)~Parabolic validation curve ($N=256$) through epoch 70 and (b)~five-epoch held-out test comparisons ($N=256$; Table~\ref{tab:parabolic-test}). (c--d)~Single-view billiards results on the 256-scene high-motion test set. SMF uses $\lambda=100$ at L20 throughout; held-out test results appear in Tables~\ref{tab:parabolic-test}--\ref{tab:billiards-seeds}.}
\label{fig:curves}
\end{figure*}

\subsection{Controlled Motion Prediction}
\label{sec:parabolic}

We first evaluate a rotated constant-acceleration parabolic simulation inspired by PhyWorld~\cite{r44}. Each nine-frame $384\times384$ clip contains three colored disks moving under constant acceleration: the model observes five history frames and predicts four future frames. Whereas in simpler constant-velocity control simulations standard FM already learns quickly and SMF offers a modest early edge, curved trajectories break linear position extrapolation: in Fig.~\ref{fig:curves}a, SMF establishes a substantial early validation lead on parabolic motion, matching 70-epoch FM by epoch 50 and staying ahead through epoch 70.

\begin{table}[t]
\centering
\footnotesize
\renewcommand{\arraystretch}{0.92}
\caption{\textbf{Parabolic motion prediction on held-out test ($N=256$).} Success requires error $\le 8$~px (missed disks count as failures); ADE conditions on detected disks. Middle rows report independent three-seed replications at five epochs.}
\label{tab:parabolic-test}
\TableParabolicTest
\end{table}

\begin{figure}[t]
\centering
\includegraphics[width=0.92\columnwidth]{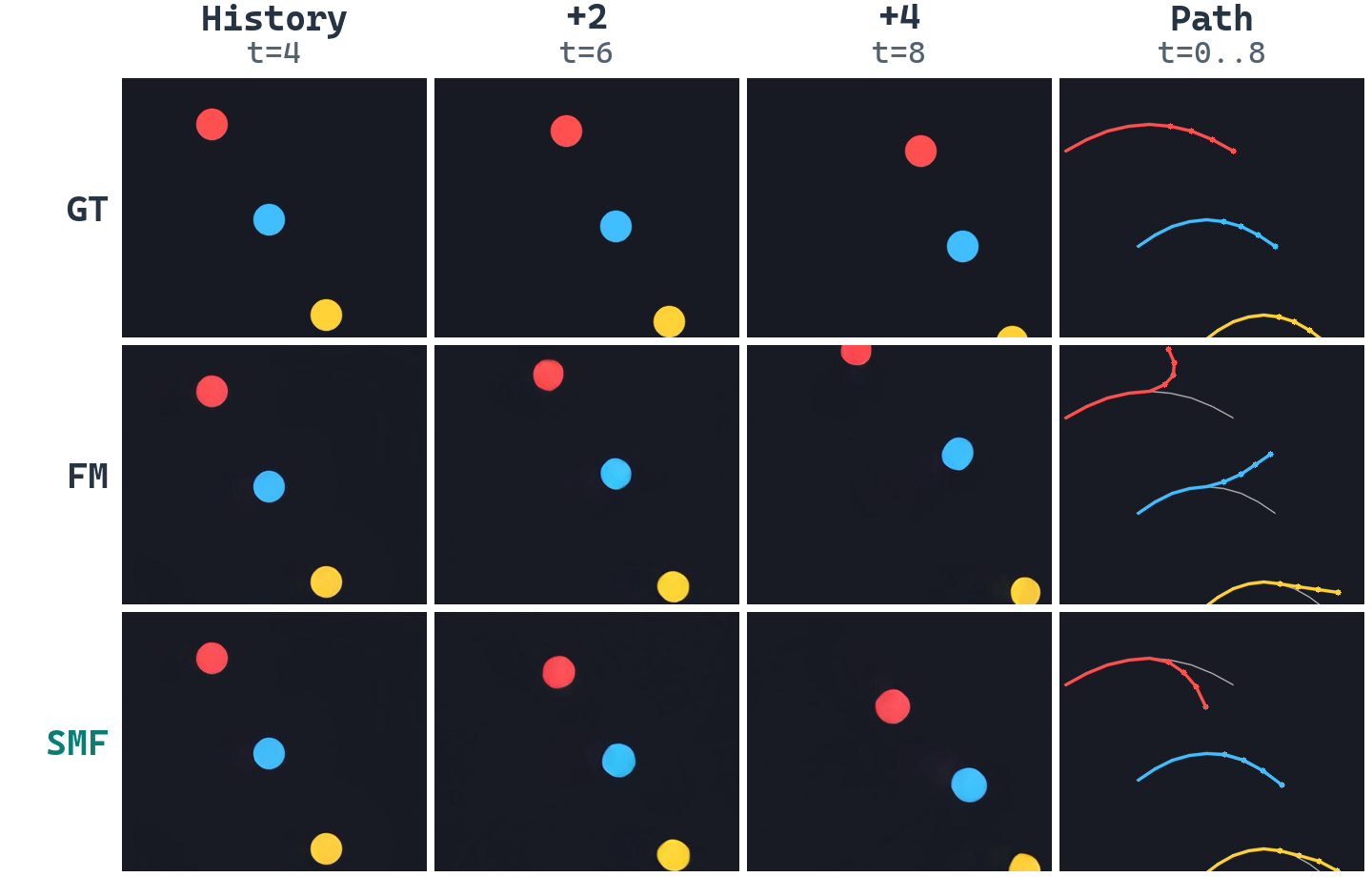}
\caption{\textbf{Parabolic continuation at five epochs.} Observed apex frame ($t=4$), generated frames at $+2$ ($t=6$) and $+4$ ($t=8$), and full trajectories ($t=0$--$8$, with gray GT curves; full comparison across all baselines in Fig.~\ref{fig:qual-parabolic}). FM curves upward after the apex, whereas SMF follows the downward parabolic trajectory.}
\label{fig:parabolic-qual}
\end{figure}

\paragraph{Main comparison and multi-seed stability.}
In Table~\ref{tab:parabolic-test} and Fig.~\ref{fig:curves}b, five-epoch SMF ($\lambda=100$) raises trajectory success from $37.99\%$ to \textbf{48.32\%} and cuts average displacement error (ADE) by \textbf{25.3\%} relative to FM (Figs.~\ref{fig:parabolic-qual} and~\ref{fig:qual-parabolic}), outperforming label-matched \textbf{GAD} ($38.07\%$) and head-matched \textbf{Destination Disp.} ($39.39\%$) by $10.26$ and $8.93$~pp despite identical trajectory labels. Independent three-seed replications (varying data order, diffusion noise, and head initialization) confirm a highly consistent $+10.80\pm2.57$~pp test gain over FM ($48.27\%$ vs.\ $37.47\%$), winning on every seed. Broad hyperparameter sweeps over loss weights and layer taps do not close this gap for any baseline (all validation-selected baseline variants remain at $37.25\%$--$39.39\%$ test success), whereas increasing SMF's supervision weight ($\lambda=400$) pushes five-epoch test success past $51.6\%$ and scaling dataset size yields smooth further gains. At 70 epochs, SMF continues to outperform FM and all auxiliary baselines on held-out test (Table~\ref{tab:parabolic-test}, bottom).

\subsection{Autoregressive Billiards Video Prediction}
\label{sec:billiards}

\paragraph{Data, evaluation, and training settings.}
We train on 4,096 scenes from NVIDIA PhysicalAI billiards videos~\cite{r12}, conditioning on nine observed frames $t=0$--$8$ across clean chunks $z_0$--$z_2$ to generate twelve future frames $t=9$--$20$ across chunks $z_3$--$z_5$. Held-out evaluation covers a primary 256-scene high-motion test set, its 1,024-scene high-motion extension, and 1,000 uncurated scenes sampled uniformly from the remaining test pool. We track ball surface points initialized at $t=8$ with TAPNext++~\cite{r11}, reporting final displacement error (FDE) at $t=20$ as the primary metric, ADE over $t=9$--$20$, missed balls under a YOLO detector (unmatched rate), perceptual distance (LPIPS), and latent MSE. Standard training uses 8,192 sequences from the interaction-centered \emph{ImpactZone} view with horizontal flips (2,000 updates); extended training adds oblique \emph{Corner}, overhead \emph{TopDown}, and cue-aligned \emph{BehindCue} views of the same scenes (20,480 sequences, 6,000 updates).

\begin{table}[t]
\centering
\footnotesize
\renewcommand{\arraystretch}{0.92}
\caption{\textbf{Billiards prediction on the primary \emph{ImpactZone} cohort} ($N=256$) using surface-point FDE ($t=20$) and ADE ($t=9$--$20$).}
\label{tab:scaling}
\TableScaling
\end{table}

\begin{table}[t]
\centering
\footnotesize
\renewcommand{\arraystretch}{0.94}
\caption{\textbf{Three-seed billiards replication after 2,000 single-view updates} across 1,024 high-motion and 1,000 random held-out scenes (mean $\pm$ SD across training seeds; lower is better).}
\label{tab:billiards-seeds}
\TableBilliardsSeeds
\end{table}

\begin{figure}[t]
\centering
\includegraphics[width=0.92\columnwidth]{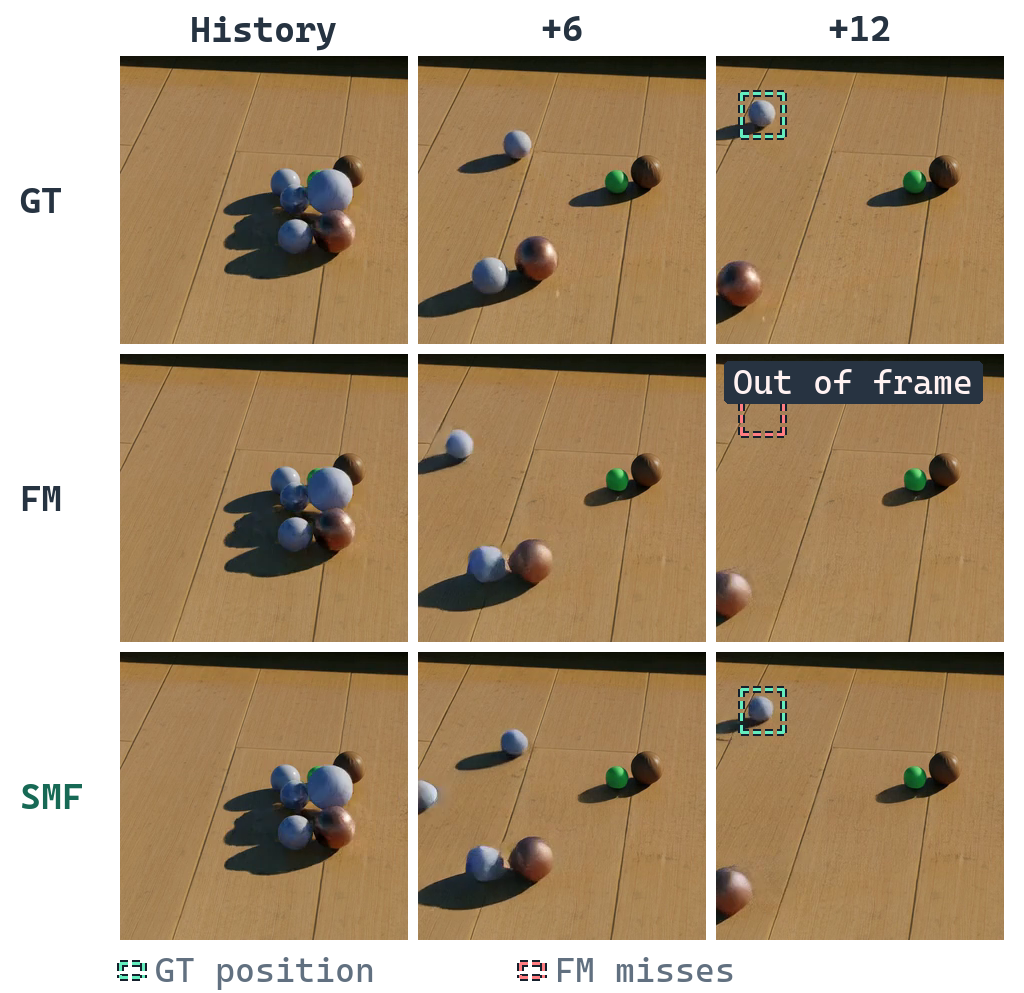}
\caption{\textbf{Single-view billiards rollout (2,000 updates).} Ground truth (GT), FM, and SMF at $t=8$, $+6$, and $+12$; the highlighted FM ball leaves the frame by $+12$, whereas SMF stays near GT.}
\label{fig:rollout}
\end{figure}

\paragraph{Standard-training and three-seed cohort results.}
On the primary 256-scene test set in Fig.~\ref{fig:curves}c--d and Table~\ref{tab:scaling}, SMF outperforms FM and all three auxiliary baselines in both final-frame FDE and full-rollout ADE (Figs.~\ref{fig:rollout} and~\ref{fig:qual-billiards-main}). Crucially, three-seed replications across more than 2,000 held-out scenes (Table~\ref{tab:billiards-seeds}) demonstrate that these gains are stable across random seeds and scene distributions: SMF (GT) achieves the lowest trajectory error and best perceptual fidelity (LPIPS) on both the 1,024-scene high-motion cohort (reducing mean FDE from $28.65$ to $27.40$~px and ADE from $18.78$ to $18.04$~px) and the 1,000-scene random cohort (reducing mean FDE from $19.53$ to $18.96$~px). On the high-motion set, both GT- and VGGT-supervised SMF beat FM on every individual training seed in both ADE and LPIPS, confirming that source motion supervision improves physical rollouts without trading off visual quality.

\paragraph{Extended multi-view training.}
Under the 6,000-update four-view schedule on \emph{ImpactZone} (Table~\ref{tab:scaling}, bottom; visual continuations in Figs.~\ref{fig:qual-billiards-5853}--\ref{fig:qual-billiards-7922}), GT-supervised SMF reduces FDE by $1.62$~px and ADE by $0.96$~px relative to FM while lowering unmatched rate and latent MSE, and VGGT-$\Omega$-supervised SMF~\cite{r45} similarly improves trajectory accuracy and latent MSE. Across the four camera views, trajectory gains are pronounced in \emph{ImpactZone} and \emph{Corner} while narrowing in \emph{TopDown} and \emph{BehindCue} (with point-estimate latent MSE lower in all four views): geometrically, oblique interaction-focused views exhibit larger projected displacements and clearer object separation, whereas overhead and foreshortened views compress apparent motion and crowd multiple balls into shared patches. Notably, across the full 1,024-scene high-motion cohort under four-view training, supervising \emph{only} the primary \emph{ImpactZone} view with noisy VGGT correspondences nearly matches full four-view GT supervision ($16.12$ vs.\ $16.10$~px ADE, vs.\ $16.65$~px for FM).

\subsection{Design and Representation Analysis}
\label{sec:analysis}

\paragraph{Choice of supervision depth and head.}
Table~\ref{tab:design-ablation} evaluates readout depth and head architecture on the parabolic test set ($N=256$). Unlike final-layer L4 supervision in the four-layer grid, which slows early training (Fig.~\ref{fig:grid}b), supervising clean history at any tested depth in Wan2.1 (L10--L30, $45.40\%$--$48.32\%$) substantially outperforms both five-epoch FM ($37.99\%$) and matched destination supervision ($39.39\%$), confirming that source-side placement drives the primary gain; within clean history, intermediate L20--L21 supervision provides a clear further edge over both shallower (L10) and final-layer (L30, $46.22\%$) readout. Replacing the two-layer MLP with a single linear projection matches test success ($48.32\%$), showing that the benefit comes from direct source credit assignment rather than head nonlinearity.

\begin{table}[t]
\centering
\footnotesize
\renewcommand{\arraystretch}{0.92}
\caption{\textbf{Supervision depth and head} ($N=256$ test scenes).}
\label{tab:design-ablation}
\TableDesignSummary
\end{table}

\paragraph{Post-training motion readout.}
To verify that SMF sharpens motion cues in cached history states, we discard the training head, freeze the standard-training backbones, and fit fresh Ridge and MLP probes to L20 history features on held-out test scenes disjoint from backbone and probe training. In Table~\ref{tab:model-readout}, future-side baselines leave L20 readout error nearly unchanged from FM, whereas SMF cuts probe ADE by roughly $33\%$ across all three training seeds ($13.42\to8.91$~px for Ridge, $11.52\to8.10$~px for MLP). Three additional diagnostics clarify what changes inside the network: (i)~stratifying by displacement magnitude shows that SMF's readout improvement is largest on fast-moving objects ($>24$~px, reducing Ridge error by over $6$~px across seeds), directly targeting the large-displacement regime where indirect cross-chunk attention struggles most; (ii)~probing pre-DiT features or static frame-repeat histories collapses motion prediction in both models, confirming that L20 encodes genuine multi-frame dynamics---which SMF sharpens within the first 500--1,000 updates to surpass FM's final 6,000-step readout; and (iii)~probing across all 30 blocks shows readout error reaching a sharp minimum at L20 without increasing L20 cross-chunk attention weights (while slightly reducing background attention), indicating that SMF improves rollouts by enriching what cached states represent rather than inflating single-layer attention peaks.

\paragraph{Sensitivity to target precision and slack.}
To test whether SMF requires sub-patch coordinate precision, we quantize source and target endpoints to $16\times16$ patch centers and compare $\delta_{\mathrm{slack}}=8$~px vs.\ $0$~px at L20 (Table~\ref{tab:target-precision}). On clean synthetic centroids, $8$~px and $0$~px slack perform comparably under exact targets, while under patch-center quantization $8$~px slack retains most of the gain over FM and $0$~px slack matches exact-center supervision. SMF thus retains its advantage even at the coarse patch-center resolution used by GAD and Target-Weighted FM, requiring neither sub-patch labels nor deadzone tuning; we keep the half-stride $8$~px default across tasks to tolerate noisy off-the-shelf correspondences.

\begin{table}[t]
\centering
\footnotesize
\renewcommand{\arraystretch}{0.92}
\caption{\textbf{Frozen L20 motion readout} on disjoint held-out test scenes across baselines and three training seeds.}
\label{tab:model-readout}
\TableModelReadout
\end{table}

\begin{table}[t]
\centering
\footnotesize
\renewcommand{\arraystretch}{0.92}
\caption{\textbf{Target precision and slack} ($N=256$ test scenes).}
\label{tab:target-precision}
\TableTargetPrecision
\end{table}

\paragraph{Approximate correspondence targets.}
To avoid relying on privileged simulator trajectories, we replace ground-truth centroids on \emph{ImpactZone} with noisy correspondences extracted from pretrained VGGT-$\Omega$~\cite{r45} and filtered by foreground masks, supervising all retained foreground patches. In single-view training, VGGT-supervised SMF accelerates intermediate convergence and consistently outperforms FM across three seeds on the 1,024-scene high-motion cohort (Table~\ref{tab:billiards-seeds}). Under extended multi-view training---applying VGGT supervision only to \emph{ImpactZone} while training the remaining views with FM alone---it delivers substantial FDE, ADE, and latent MSE gains over FM that closely match full four-view ground-truth SMF (Table~\ref{tab:scaling}).

\section{Conclusion and Limitations}
\label{sec:conclusion}

Intermediate clean-history states encode motion cues that guide future object localization in causal video diffusion. SMF directly supervises these states via a lightweight training-only head, accelerating convergence and improving trajectories across parabolic motion and single- and multi-view billiards across multiple training seeds while sharpening L20 motion readout. SMF requires 2D motion targets only during training---replaceable by noisy off-the-shelf VGGT-$\Omega$ correspondences---while current evaluations focus on rigid-body benchmarks (parabolic motion and three-chunk 3D collision rollouts); extending source-side motion supervision to non-rigid real-world scenes and longer self-forcing rollouts is a promising next step.

%% file: qualitative_showcase.tex
\FloatBarrier
\onecolumn

\section*{Additional Qualitative Rollouts}
\begin{figure}[H]
\centering
\includegraphics[width=0.86\textwidth]{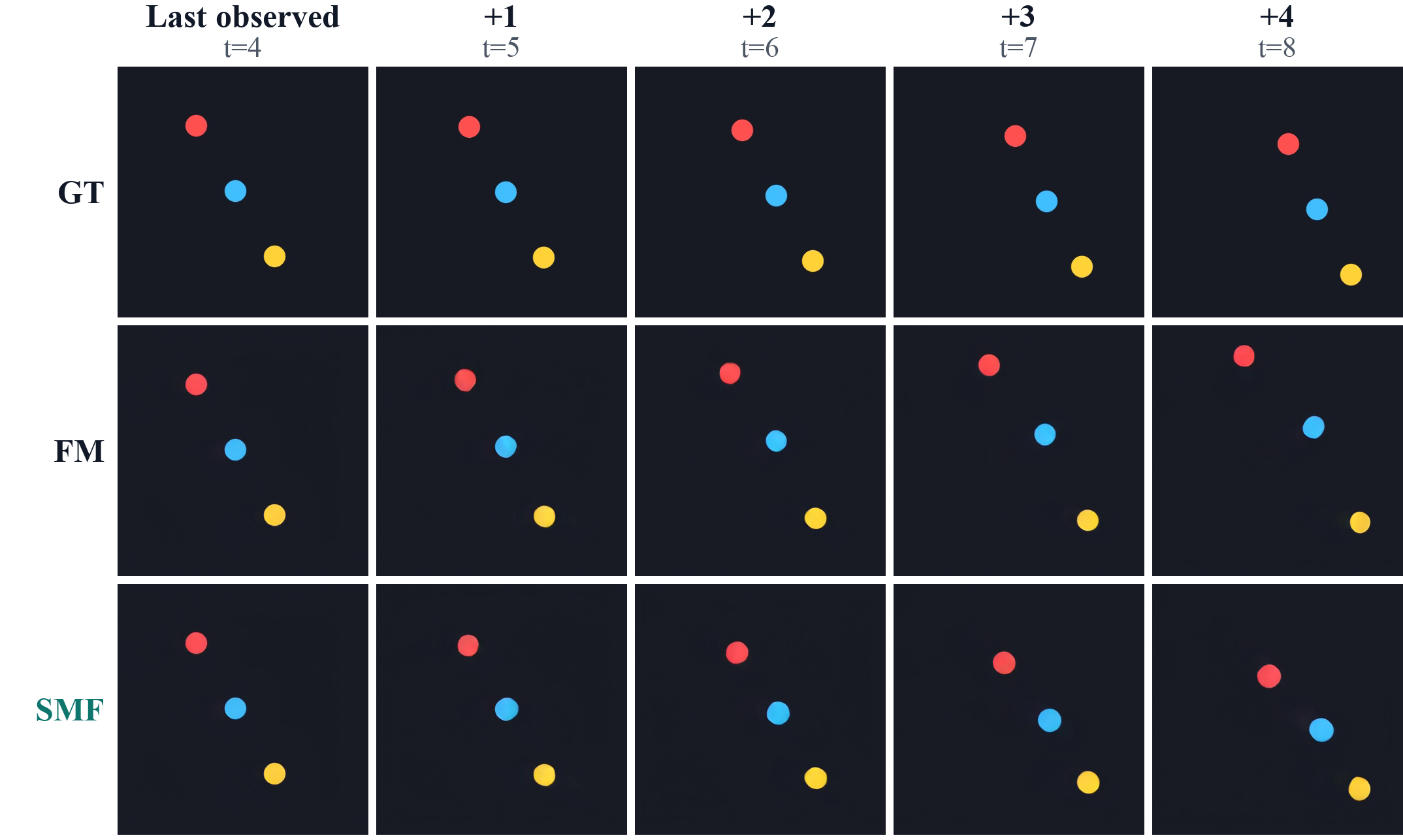}\\[6pt]
\includegraphics[width=0.92\textwidth]{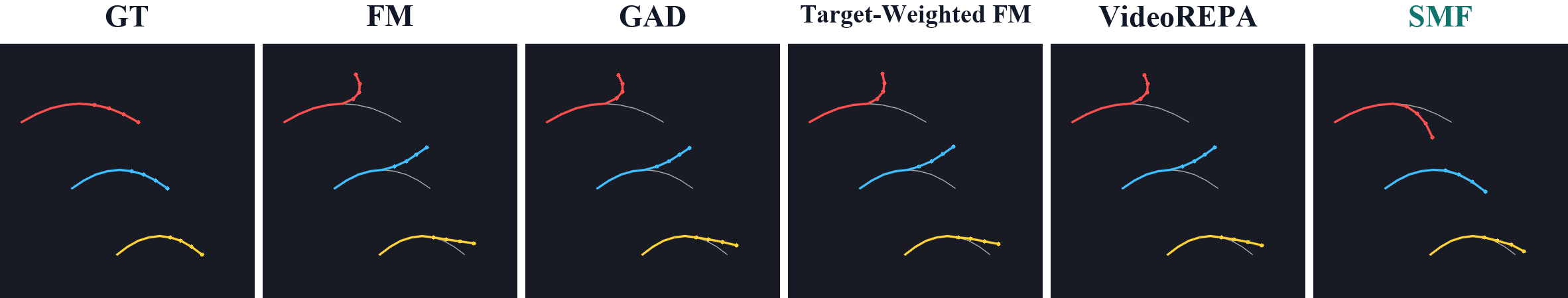}
\caption{\textbf{Parabolic continuation and all-baseline trajectories after the apex (5 epochs).} \emph{Top:} Starting from the last observed frame ($t=4$) as three disks accelerate downward, FM causes the red and blue disks to drift upward over $t=5$--$8$, whereas SMF follows the downward gravitational curve. \emph{Bottom:} Full paths from left to right (gray curves denote ground truth). GAD, Target-Weighted FM, and VideoREPA exhibit the same upward failure mode as FM on the red and blue disks and under-curve the yellow trajectory, whereas SMF tracks the downward arcs across all three objects.}
\label{fig:qual-parabolic}
\end{figure}

\begin{figure}[H]
\centering
\includegraphics[width=0.88\textwidth]{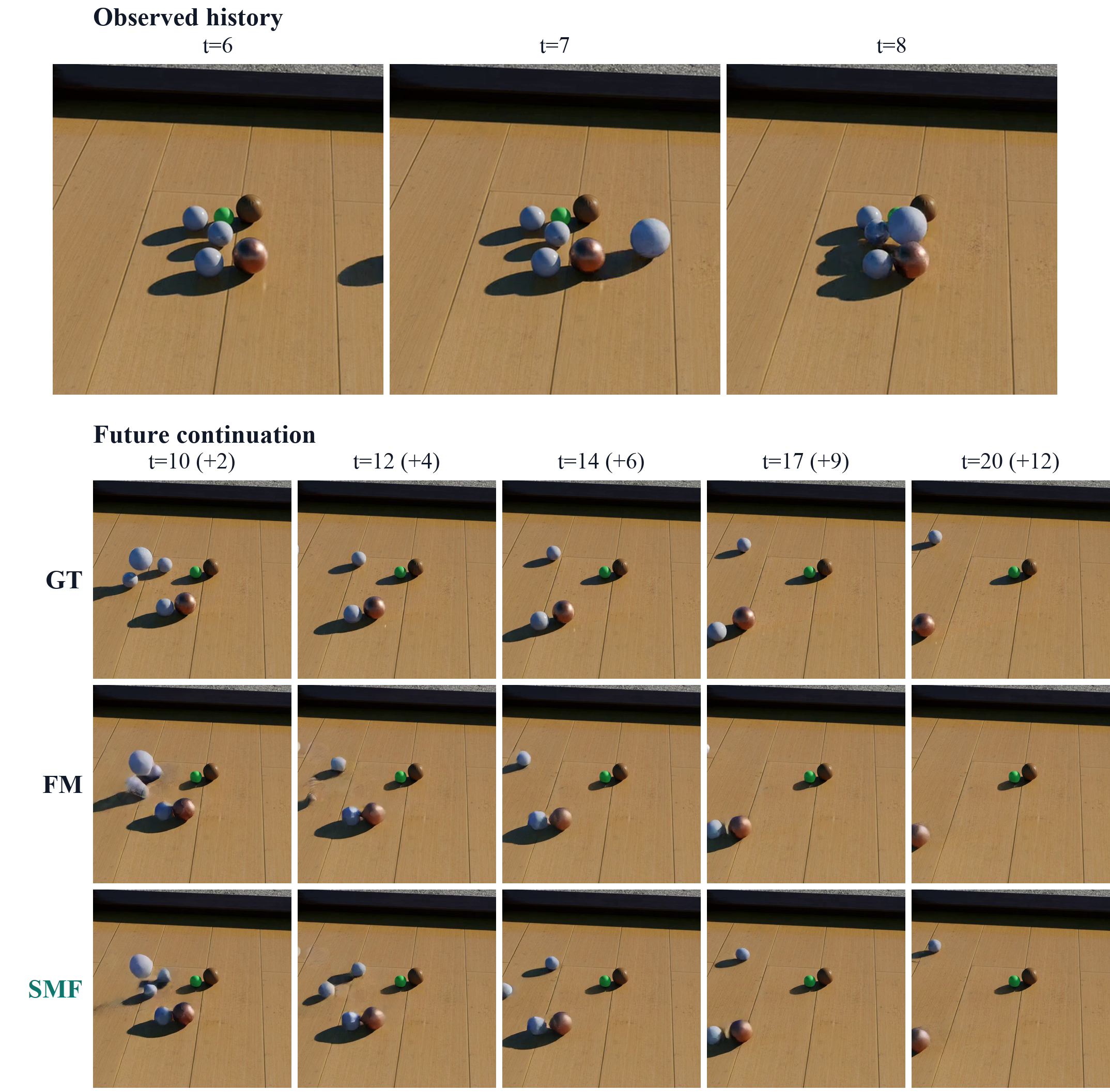}
\caption{\textbf{Single-view billiards rollout (Scene~8600, 2,000 updates).} Top row: final three observed context frames ($t=6$--$8$). Bottom grid: future continuation from $+2$ to $+12$ frames ($t=10$--$20$). In FM, the fast-moving white ball at upper left exits the frame prematurely by $t=20$, whereas SMF preserves its trajectory near the upper-left boundary in agreement with ground truth (rollout ADE: $24.61$~px for FM vs.\ $11.33$~px for SMF).}
\label{fig:qual-billiards-main}
\end{figure}

\begin{figure}[H]
\centering
\includegraphics[width=0.86\textwidth]{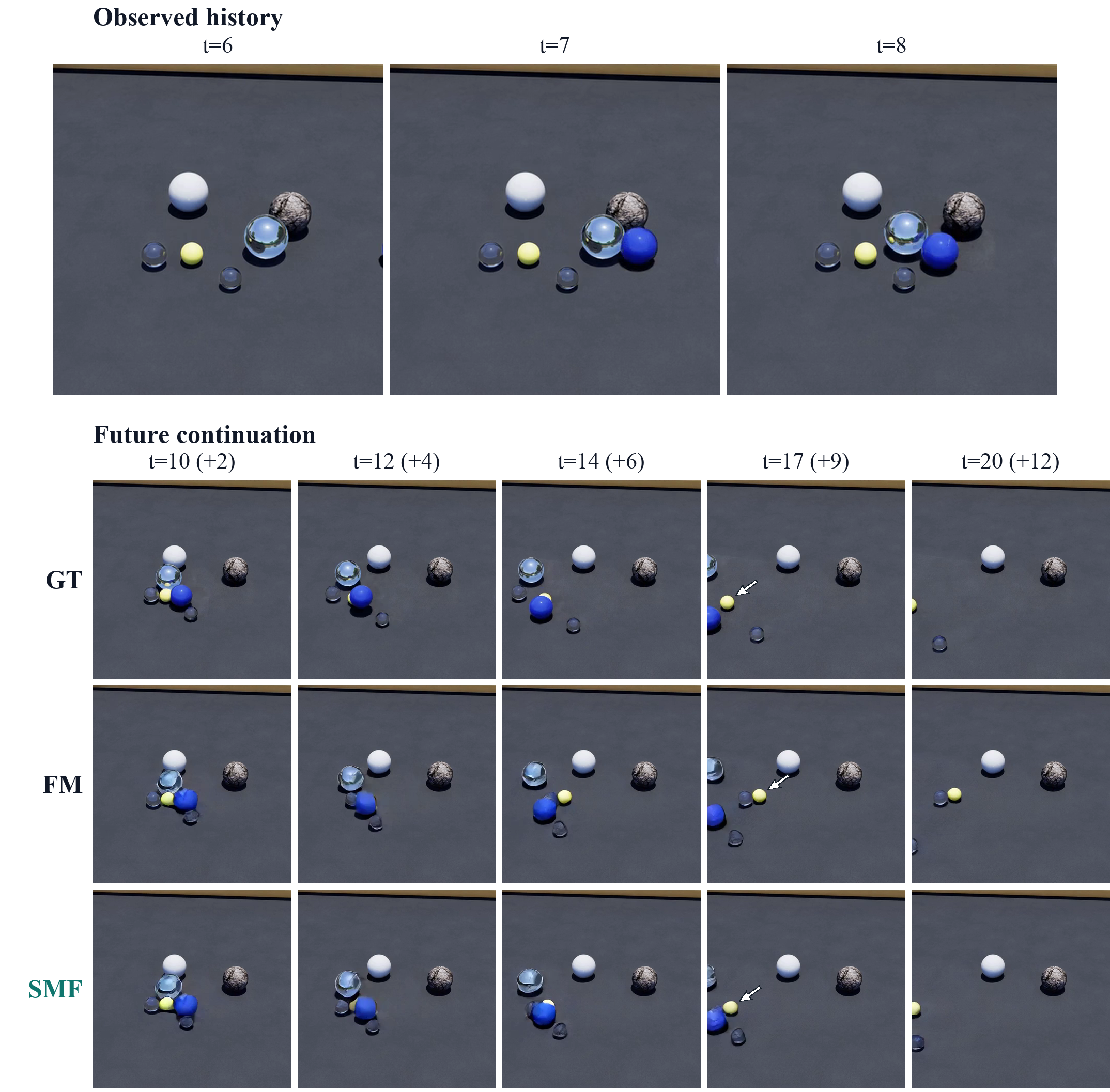}
\caption{\textbf{Multi-ball collision rollout near the frame boundary (Scene~5853, 6,000 four-view updates).} White arrows at $t=17$ highlight the yellow ball deflected leftward after impact. By $t=20$, the yellow ball reaches the left boundary in both ground truth and SMF, whereas FM underestimates its post-impact velocity and leaves it well inside the table (rollout ADE: $18.93$~px for FM vs.\ $9.80$~px for SMF).}
\label{fig:qual-billiards-5853}
\end{figure}

\begin{figure}[H]
\centering
\includegraphics[width=0.88\textwidth]{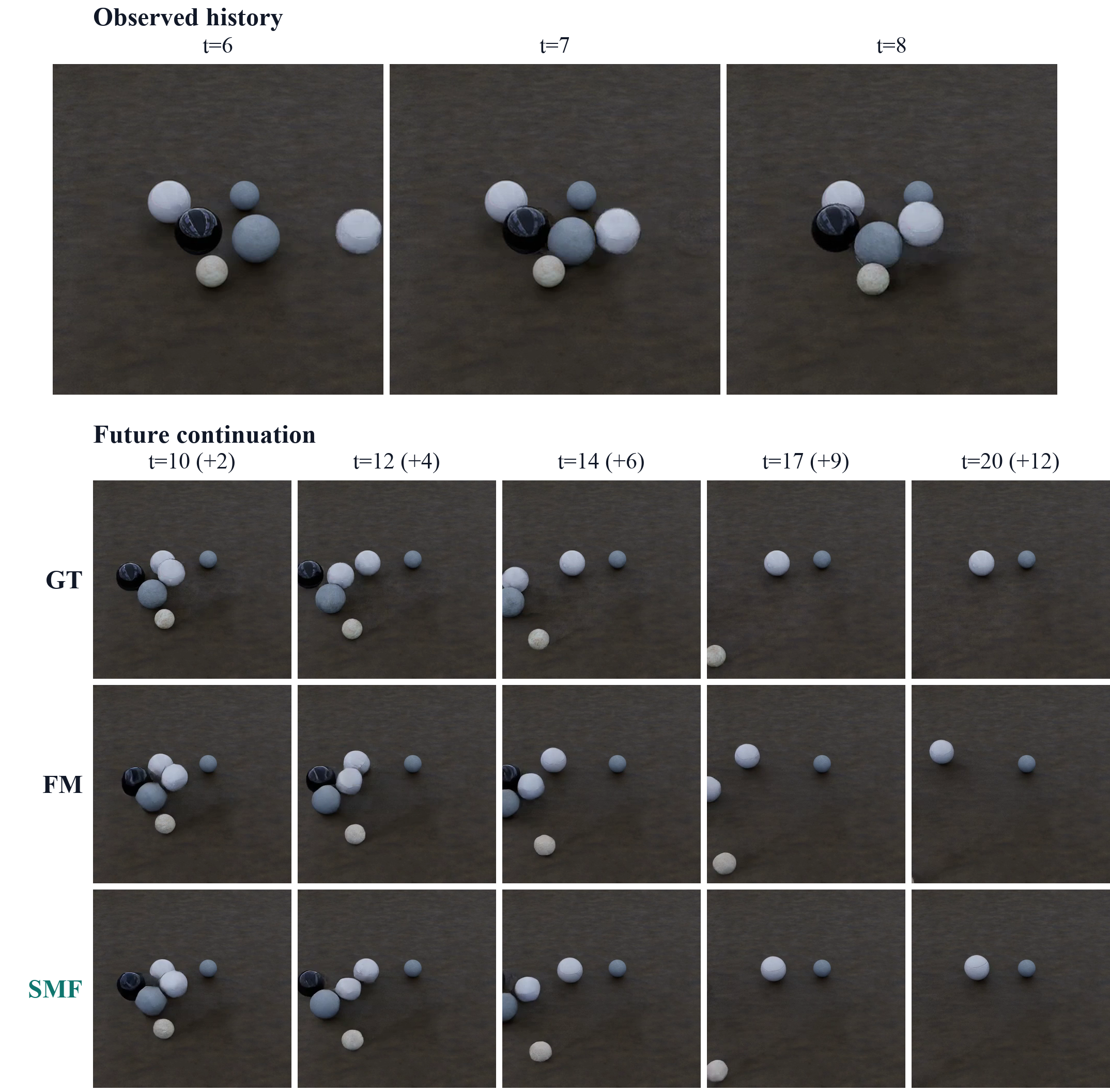}
\caption{\textbf{Six-ball cluster dispersion (Scene~7229, 6,000 four-view updates).} As the central cluster scatters after impact, compare the white ball and the small gray ball to its right across $t=12$--$20$: their relative spacing remains stable in ground truth and SMF, whereas FM causes the white ball to drift toward the upper left (rollout ADE: $15.67$~px for FM vs.\ $8.71$~px for SMF).}
\label{fig:qual-billiards-7229}
\end{figure}

\begin{figure}[H]
\centering
\includegraphics[width=0.88\textwidth]{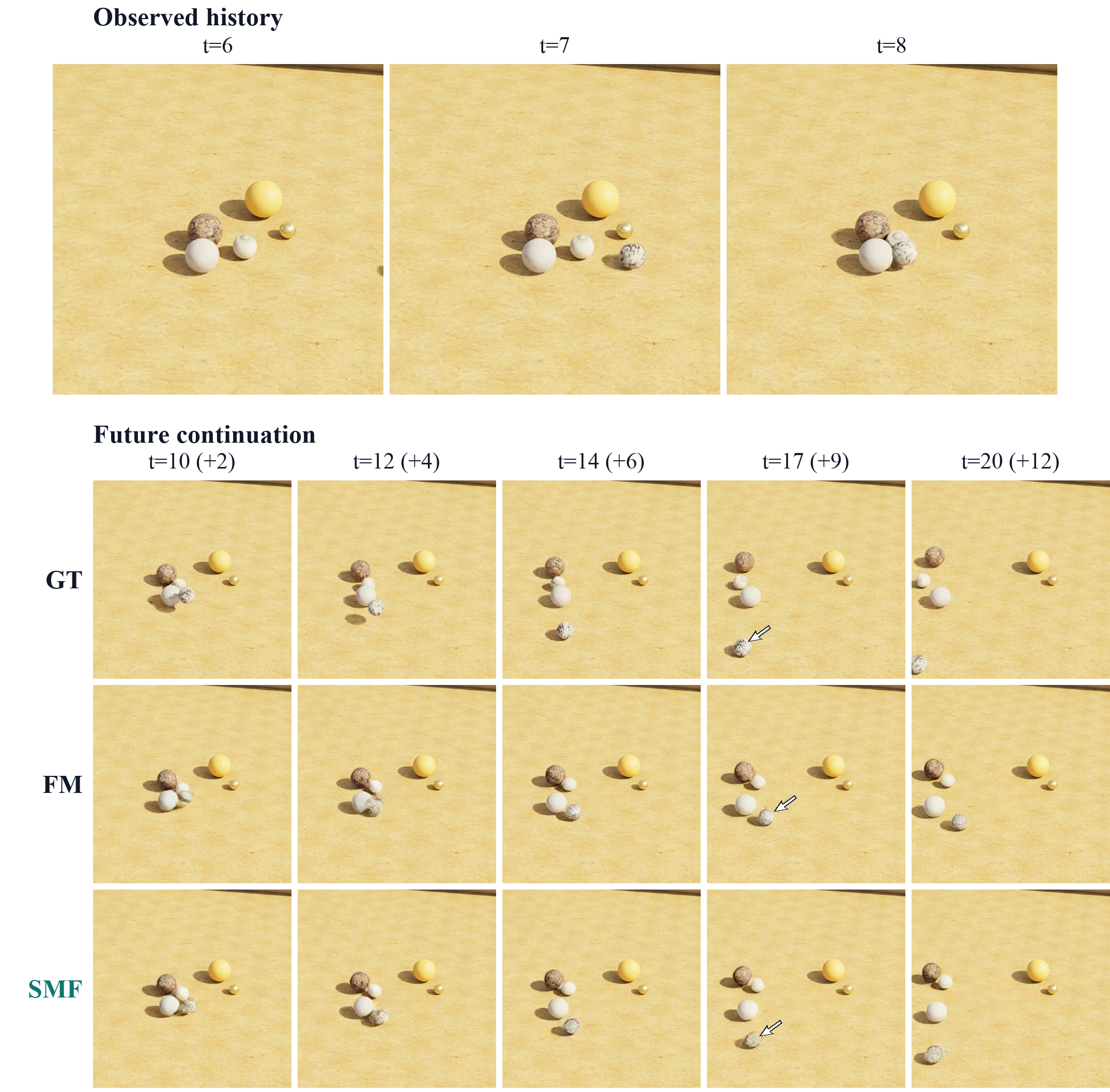}
\caption{\textbf{Multi-ball approach and deflection (Scene~7922, 6,000 four-view updates).} The speckled ball (arrows at $t=17$) enters from the right and deflects downward past the cluster. By $t=20$, it travels well below the white ball toward the bottom-left corner in ground truth and SMF, whereas FM stalls its downward motion near the cluster (rollout ADE: $23.12$~px for FM vs.\ $14.99$~px for SMF).}
\label{fig:qual-billiards-7922}
\end{figure}

\noindent Figures~\ref{fig:qual-parabolic}--\ref{fig:qual-billiards-7922} present full-sequence visual continuations complementing Sections~\ref{sec:parabolic} and~\ref{sec:billiards}, comparing ground-truth videos (GT), vanilla flow matching (FM), future-side auxiliary baselines, and Source Motion Forcing (SMF) across nonlinear parabolic trajectories and multi-ball 3D collisions.
\vspace{0.6em}

\clearpage

\clearpage

\clearpage

\clearpage
